\documentclass{article} 
\usepackage[final]{colm2026_conference}

\usepackage{microtype}
\usepackage{hyperref}
\usepackage{url}
\usepackage{booktabs}
\usepackage{lineno}
\usepackage{amsmath}
\usepackage{amssymb}
\usepackage{bm}
\usepackage{graphicx}
\usepackage{tabularx}
\usepackage{float}
\usepackage{enumitem}
\usepackage{placeins}
\usepackage{xcolor}
\usepackage{pifont}
\usepackage{tcolorbox}
\usepackage{tikz}
\usetikzlibrary{arrows.meta, decorations.pathreplacing}
\usepackage[capitalize,noabbrev,nameinlink]{cleveref}
\usepackage[normalem]{ulem}
\usepackage{etoolbox}
\AtBeginEnvironment{table}{\setlength{\belowcaptionskip}{6pt}}  

\definecolor{darkblue}{rgb}{0, 0, 0.5}
\hypersetup{colorlinks, linkcolor=darkblue, citecolor=darkblue, urlcolor=darkblue}

\definecolor{isred}{HTML}{C65A46}
\definecolor{scteal}{HTML}{268579}
\definecolor{tisblue}{HTML}{4477AA}
\definecolor{qblue}{HTML}{4A9BD1}
\definecolor{porange}{HTML}{F0964F}
\definecolor{porangedark}{HTML}{D9782E}
\definecolor{amber}{HTML}{F0A35E}
\definecolor{amberdark}{HTML}{D9822E}
\definecolor{klpurple}{HTML}{8A63B8}
\definecolor{decayorange}{HTML}{D4702A}
\definecolor{inkgray}{HTML}{333333}
\definecolor{ink2}{HTML}{6E6E6E}
\definecolor{panelbg}{HTML}{F7F8FA}
\definecolor{panelline}{HTML}{DADDE2}
\definecolor{arrowgray}{HTML}{A3ACB7}
\definecolor{notegray}{HTML}{C9CDD3}
\definecolor{step1bg}{HTML}{FBF2D9}
\definecolor{step1line}{HTML}{E5C877}
\definecolor{step1ink}{HTML}{7A5A12}
\definecolor{step2bg}{HTML}{1F2937}
\definecolor{srcblue}{HTML}{3D6FAE}

\definecolor{gridgray}{RGB}{243,243,243}
\newtcolorbox{notationbox}{colback=gridgray, colframe=gridgray, boxrule=0pt, arc=2pt, left=6pt, right=6pt, top=4pt,
  bottom=4pt, boxsep=0pt}

\setlist{itemsep=2pt, topsep=4pt, parsep=0pt}
\newcommand{\cmark}{\textcolor{green!45!black}{\ding{51}}}
\newcommand{\xmark}{\textcolor{red!70!black}{\ding{55}}}
\newcommand{\KL}{\mathrm{KL}}
\newcommand{\E}{\mathbb{E}}

\title{Drift and Distance: When Is Score Centering\\Enough in Asynchronous RL?}

\author{Shu Liu$^{1*}$ \quad Qi Fang$^{2*}$ \quad Shubham Agarwal$^{1}$ \\
$^1$UC Berkeley \quad $^2$Paper Instruments \quad $^*$Equal contribution \\
\url{https://github.com/rl-cookbook/sc-drift-and-distance}}

\begin{document}

\ifcolmsubmission
\linenumbers
\fi

\maketitle
\lhead{}

\begin{abstract}
\setlength{\parskip}{4pt}
In asynchronous reinforcement learning (RL) for large language models, the trainer learns from data that an older
policy sampled. Score centering (SC) removes drift, the most harmful error that this staleness causes. Prior work pairs
SC with truncated importance sampling (TIS) and trains stably, while other work finds that the same combination
can collapse. We find that both results are right, each in its own setting. What separates the settings is how far the
trainer moves from the sampler before fresh data arrives. We call this distance and measure it with the KL between the
two. A larger batch averages away the noise part of this distance, while the signal part is learning itself and piles
up on stale data.

We vary staleness, batch size, and learning rate on Qwen3.5-0.8B-Base and Qwen3.5-4B-Base. Without SC, training
collapses with or without importance sampling. With SC, training stays stable while the trainer stays close to the
sampler, but it can still collapse with small batches and stale data. In these settings, TIS and masked importance sampling (MIS) keep the trainer somewhat
closer, but do not prevent collapse. A KL penalty toward the sampler prevents collapse but requires tuning,
and even a tuned penalty only comes close to matching a lower learning rate. A
larger batch, a lower learning rate, or less staleness each rescue SC by shrinking a different part of the distance.

\end{abstract}

\begin{figure}[H]
  \centering
  \includegraphics[width=\linewidth]{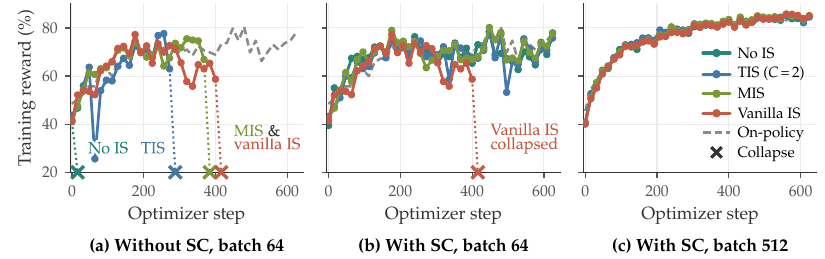}%
  \caption{\textbf{Score centering removes drift, and a larger batch then keeps the trainer close.} Training reward of
  Qwen3.5-0.8B-Base on GSM8K at a maximum staleness of 15. (a) Without SC, all four variants collapse. (b) With SC,
  no IS (SC alone), TIS, and MIS train to the end, while vanilla IS, which SC does not change, still collapses. (c) At
  batch 512, all four keep up with on-policy training.}
  \label{fig:hero}
\end{figure}

\section{Introduction}
\label{sec:intro}

In asynchronous RL for large language models (LLMs), the sampler generates responses while the trainer updates the
policy \citep{fu2025,pipelineRL}. The trainer therefore learns from data that an older policy produced, creating a gap
called \emph{staleness}. Even without staleness, the two sides can differ. Setup bugs in temperature, top-p, top-k,
MoE routing, or tokenization are easy to fix, but different kernels and lower-precision sampling always leave a small
mismatch \citep{fang2025,yao2025}.

Score centering (SC) removes the most harmful error that staleness and mismatch cause, a systematic push we call
\emph{drift} \citep{marek2026}. Do we need anything beyond SC? The SC paper pairs SC with truncated importance sampling
(TIS) and trains stably. \citet{zhang2026kl} finds that the same combination can collapse and adds a KL penalty that
decays with staleness, while Thinking Machines' StableReinforce \citep{tinkersr} pairs SC with a constant KL penalty.
The question we ask is, why does the same recipe work in one setup and fail in another?

To find out, we test SC with and without common corrections, such as importance sampling and a KL penalty, while
varying staleness, batch size, and learning rate (\Cref{sec:setup}). We train Qwen3.5-0.8B-Base on GSM8K and check the
main results on Qwen3.5-4B-Base with the harder DAPO-Math-17k.

\paragraph{Our findings.}
\begin{itemize}[leftmargin=1.2em]
  \item \textbf{SC removes the most harmful error.} At small batches, training without SC collapses with or without
  importance sampling, for different reasons, while SC alone trains to the end (\Cref{sec:grid}).
  \item \textbf{After SC, what matters is distance, and part of it is learning itself.} The remaining risk is how far
  the trainer moves from the sampler before fresh data arrives. We call this \emph{distance} and measure it with their
  KL, which has a noise part and a signal part. A larger batch averages away the noise. The signal part is learning,
  which piles up on old data, so less staleness or a lower learning rate shrinks it (\Cref{sec:distance}).
  \item \textbf{Extra additions to SC help less than expected.} In our small-batch, high-staleness settings, TIS and
  MIS keep the trainer somewhat closer to the sampler but do not prevent collapse. Pairing them with top-p sampling and
  mask replay avoids the sudden KL jump by blocking entropy blow-up, but can trade it for entropy collapse. A KL penalty
  prevents collapse, but even when tuned it only comes close to matching a lower learning
  rate (\Cref{sec:fixes}).
\end{itemize}

\section{Background and Setup}
\label{sec:background}

This section introduces the two errors of off-policy data and the corrections that target them
(\Cref{sec:errors,sec:corrections}), then describes how we test when SC alone is enough
(\Cref{sec:when,sec:setup}).

\subsection{Two Errors of Off-Policy Data}
\label{sec:errors}

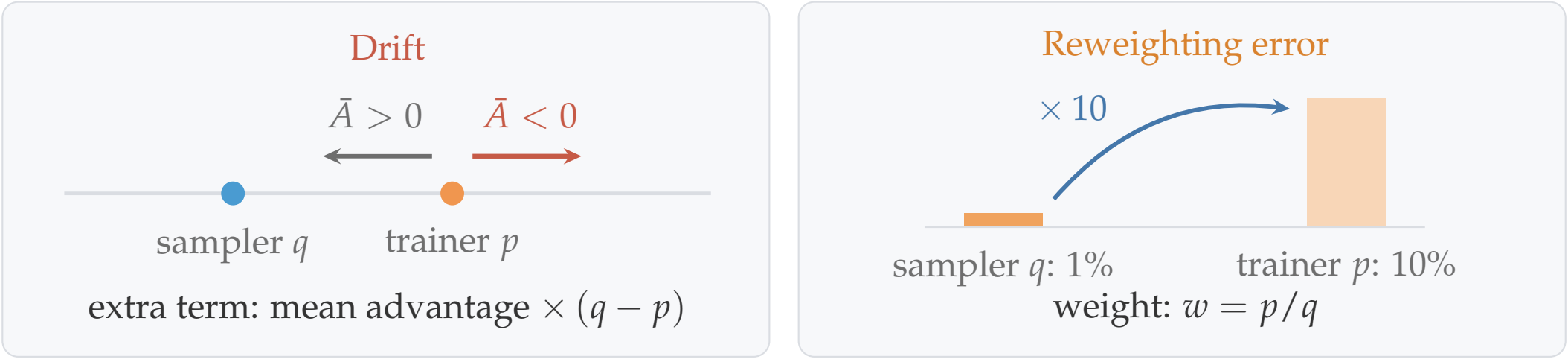
\begin{figure}[t]
  \centering
\begin{tikzpicture}[x=1cm, y=1cm, font=\small, >={Stealth[length=4.5pt, width=4pt]}]
  \foreach \x in {0, 7.08} {
    \draw[panelline, fill=panelbg, rounded corners=4pt] (\x, 0) rectangle ++(6.82, 3.15);
  }
  \node[text=isred] at (3.425, 2.75) {Drift};
  \draw[panelline, line width=0.9pt] (0.55, 1.45) -- (6.3, 1.45);
  \fill[qblue] (2.05, 1.45) circle (3pt);
  \fill[porange] (4.0, 1.45) circle (3pt);
  \node[text=ink2, font=\footnotesize, anchor=north] at (2.05, 1.27) {sampler $q$};
  \node[text=ink2, font=\footnotesize, anchor=north] at (4.0, 1.27) {trainer $p$};
  \draw[->, ink2, line width=1.1pt] (3.82, 1.78) -- (2.85, 1.78);
  \draw[->, isred, line width=1.2pt] (4.18, 1.78) -- (5.15, 1.78);
  \node[text=ink2, font=\footnotesize, anchor=south east] at (3.86, 1.9) {$\bar A > 0$};
  \node[text=isred, font=\footnotesize, anchor=south west] at (4.14, 1.9) {$\bar A < 0$};
  \node[text=inkgray, font=\footnotesize] at (3.425, 0.42) {extra term: mean advantage $\times\,(q - p)$};
  \node[text=amberdark] at (10.525, 2.75) {Reweighting error};
  \fill[amber] (8.55, 1.15) rectangle (9.25, 1.27);
  \fill[amber!45] (11.6, 1.15) rectangle (12.3, 2.3);
  \draw[panelline] (8.2, 1.15) -- (12.65, 1.15);
  \node[text=ink2, font=\footnotesize, anchor=north] at (8.9, 1.07) {sampler $q$: 1\%};
  \node[text=ink2, font=\footnotesize, anchor=north] at (11.95, 1.07) {trainer $p$: 10\%};
  \draw[->, tisblue, line width=1.1pt] (9.35, 1.4) to[bend left=28] (11.45, 2.2);
  \node[text=tisblue, font=\footnotesize, anchor=south east] at (9.95, 1.95) {$\times\,10$};
  \node[text=inkgray, font=\footnotesize] at (10.525, 0.42) {weight: $w = p/q$};
\end{tikzpicture}%
%
  \vspace{-5.5pt}
  \caption{\textbf{Off-policy data introduces two errors.} Drift (left) pushes the trainer along $q - p$, in a
  direction set by the mean advantage. The reweighting error (right) is corrected by weighting each token by $p/q$.}
  \label{fig:two_errors}
\end{figure}

Standard policy gradient assumes that tokens are sampled from the active trainer $p$, so its expected update is
$\E_{x \sim p}[A \nabla \log p(x)]$, where $A$ is the advantage of token $x$ \citep{reinforce}. In practice, rollouts
originate from a sampler $q$ that differs from $p$ owing to staleness or setup mismatches. Consequently, the trainer
evaluates $\E_{x \sim q}[A \nabla \log p(x)]$, which makes the optimization off-policy and induces two types of error
(\Cref{fig:two_errors}, \citealp{marek2026,zhang2026kl}).

\paragraph{Drift.} Under on-policy training, the expected policy gradient contains only the learning signal: it raises
the probability of high-advantage tokens. When the data comes from the sampler instead, the expected gradient picks up
an extra term that does not depend on which token is better. With a softmax over logits $z$, and with
$\bar A = \E_q[A]$ the mean advantage at the prefix, the expected logit gradient splits into two terms
(\Cref{app:derivation}):
\begin{equation}
\E_{x \sim q}\big[A \, \nabla_z \log p(x)\big] \;=\; \underbrace{\E_{x \sim q}\big[(A - \bar A)\, e_x\big]}_{\text{learning
signal}} \;+\; \underbrace{\bar A \, (q - p)}_{\text{drift}},
\label{eq:drift}
\end{equation}
where $e_x$ is the one-hot vector of token $x$. The drift term points along $q - p$ and is scaled by the mean advantage
at the prefix.

\paragraph{Reweighting error.} The sampler draws tokens from its own distribution, but the trainer needs feedback
weighted by its own. If the trainer assigns 10\% to a token that the sampler assigns 1\%, the token appears
10$\times$ less often than the trainer needs. Weighting it by 10 restores the balance. Importance sampling writes the
on-policy target as an average over the data of the sampler:
\begin{equation}
\E_{x \sim p}\big[A \, \nabla \log p(x)\big] \;=\; \E_{x \sim q}\Big[\tfrac{p(x)}{q(x)} \, A \, \nabla \log p(x)\Big].
\label{eq:is}
\end{equation}
Without the weight $w = p/q$, each token counts with the frequency of the sampler instead of the trainer, and this
error grows with the KL between the two policies. With the weight, the average is correct, but its variance grows with
$\E_q[w^2]$.

\subsection{Three Corrections}
\label{sec:corrections}

Three corrections are in common use. Score centering targets drift, importance sampling targets reweighting error, and
a KL penalty keeps the trainer near the sampler. The first two can be written as a single per-token update direction:
\begin{equation}
\hat{g} \;=\; A \Big( w(x) \, \nabla \log p(x) \;-\; \E_{x' \sim q}\big[w(x') \, \nabla \log p(x')\big] \Big),
\label{eq:unified}
\end{equation}
where the expectation runs over all candidate tokens at that position under the sampler $q$ (recorded during
generation).

\paragraph{Score centering (SC)} is the second term of \Cref{eq:unified}. With no IS ($w = 1$), it subtracts each token's average score under the sampler, canceling drift without adding weights. The
reweighting error remains.

\paragraph{Importance sampling (IS)} sets $w = p(x)/q(x)$ to correct reweighting error (\Cref{eq:is}), at the cost of
higher variance driven by extreme weights ($\E_q[w^2]$). Vanilla IS also removes drift in expectation
($\E_q[w \nabla \log p] = \E_p[\nabla \log p] = 0$), so SC + vanilla IS equals vanilla IS. To limit variance,
truncated IS (TIS) caps weights at $w = \min(p(x)/q(x),\, C)$ \citep{ionides2008,yao2025}, and masked IS (MIS) keeps
$w = p(x)/q(x)$ inside $[C_{\mathrm{low}}, C_{\mathrm{high}}]$ and drops tokens outside it \citep{liu2025speed}. Pairing either with SC removes drift
on the truncated or masked tokens.

\paragraph{A KL penalty} adds $\beta\, \KL(q \,\|\, p_\theta)$ to the loss and pulls the trainer back toward the
sampler with strength $\beta$ \citep{zhang2026kl,tinkersr}.

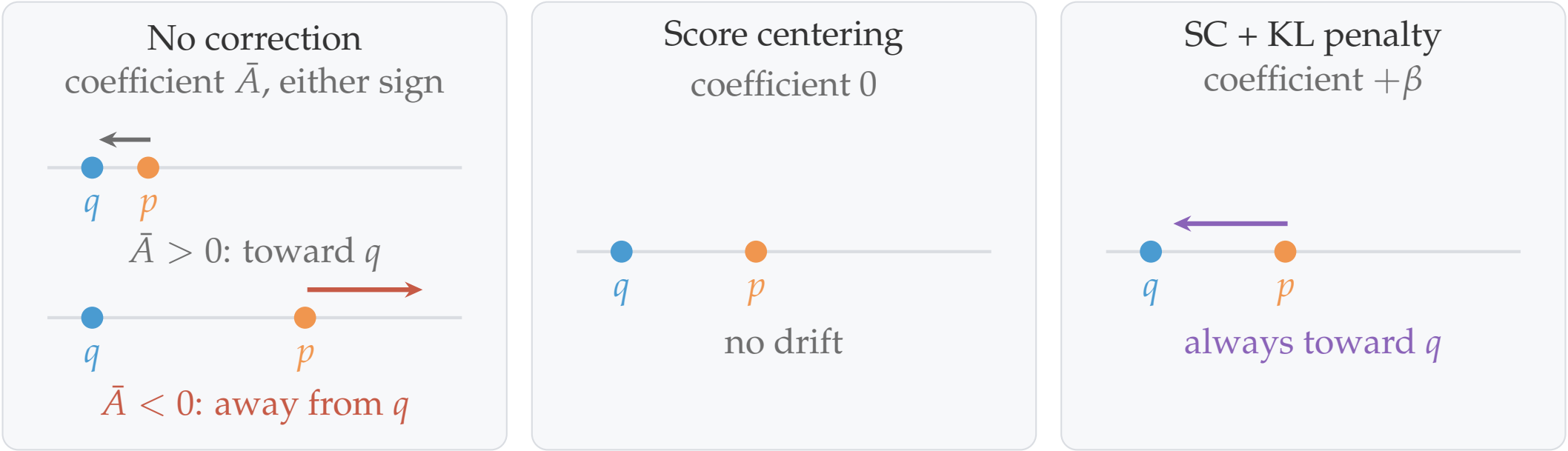
\begin{figure}[t]
  \centering
\begin{tikzpicture}[x=1cm, y=1cm, font=\small, >={Stealth[length=4.5pt, width=4pt]},
    dot/.style={circle, inner sep=0pt, minimum size=5.6pt}, lab/.style={font=\footnotesize, anchor=north}]
  \def\pw{4.5}
  \foreach \i/\title/\sub in {0/No correction/{coefficient $\bar A$, either sign}, 1/Score centering/{coefficient $0$},
                              2/SC + KL penalty/{coefficient $+\beta$}} {
    \pgfmathsetmacro{\x}{\i * (\pw + 0.225)}
    \draw[panelline, fill=panelbg, rounded corners=4pt] (\x, 0) rectangle ++(\pw, 4.0);
    \node[text=inkgray] at (\x + \pw / 2, 3.68) {\title};
    \node[text=ink2, font=\footnotesize] at (\x + \pw / 2, 3.28) {\sub};
  }
  \begin{scope}[yshift=0.3cm]
  \draw[panelline, line width=0.8pt] (0.4, 2.22) -- (4.1, 2.22);
  \node[dot, fill=qblue] at (0.8, 2.22) {};
  \node[dot, fill=porange] at (1.3, 2.22) {};
  \node[lab, text=qblue] at (0.8, 2.1) {$q$};
  \node[lab, text=porange] at (1.3, 2.1) {$p$};
  \draw[->, ink2, line width=1.1pt] (1.32, 2.47) -- (0.86, 2.47);
  \node[lab, text=ink2] at (2.25, 1.76) {$\bar A > 0$: toward $q$};
  \draw[panelline, line width=0.8pt] (0.4, 0.88) -- (4.1, 0.88);
  \node[dot, fill=qblue] at (0.8, 0.88) {};
  \node[dot, fill=porange] at (2.7, 0.88) {};
  \node[lab, text=qblue] at (0.8, 0.76) {$q$};
  \node[lab, text=porange] at (2.7, 0.76) {$p$};
  \draw[->, isred, line width=1.2pt] (2.72, 1.13) -- (3.75, 1.13);
  \node[lab, text=isred] at (2.25, 0.4) {$\bar A < 0$: away from $q$};
  \end{scope}
  \begin{scope}[xshift=4.725cm, yshift=0.15cm]
    \draw[panelline, line width=0.8pt] (0.4, 1.62) -- (4.1, 1.62);
    \node[dot, fill=qblue] at (0.8, 1.62) {};
    \node[dot, fill=porange] at (2.0, 1.62) {};
    \node[lab, text=qblue] at (0.8, 1.5) {$q$};
    \node[lab, text=porange] at (2.0, 1.5) {$p$};
    \node[lab, text=ink2] at (2.25, 1.07) {no drift};
  \end{scope}
  \begin{scope}[xshift=9.45cm, yshift=0.15cm]
    \draw[panelline, line width=0.8pt] (0.4, 1.62) -- (4.1, 1.62);
    \node[dot, fill=qblue] at (0.8, 1.62) {};
    \node[dot, fill=porange] at (2.0, 1.62) {};
    \node[lab, text=qblue] at (0.8, 1.5) {$q$};
    \node[lab, text=porange] at (2.0, 1.5) {$p$};
    \draw[->, klpurple, line width=1.2pt] (2.02, 1.87) -- (1.0, 1.87);
    \node[lab, text=klpurple] at (2.25, 1.07) {always toward $q$};
  \end{scope}
\end{tikzpicture}%
%
  \vspace{-5.1pt}
  \caption{\textbf{The coefficient each correction puts on the drift term,} which is the mean advantage times
  $(q - p)$. Without correction the coefficient can have either sign, SC sets it to 0, and SC plus a KL penalty sets it
  to $+\beta$. Importance sampling is not shown, because in expectation vanilla IS removes drift as SC does.}
  \label{fig:drift_coef}
\end{figure}

\Cref{fig:drift_coef} shows the coefficient that each correction puts on the drift term. Without correction, it is the
mean advantage at the prefix and can have either sign. A positive coefficient pulls the trainer toward the sampler.
When the sampler is a biased copy of the trainer, as with an fp8 sampler, every weight sync gives it a fresh bias, so
the pull never settles and the error accumulates \citep{marek2026}. A negative coefficient pushes the trainer away,
harder the further it has gone. SC sets the coefficient to zero. With respect to the logits, the gradient of the KL
penalty is $\beta\,(p - q)$, so SC plus a KL penalty sets the coefficient to $+\beta$, which always pulls toward the
sampler.

\subsection{When Is SC Enough?}
\label{sec:when}

SC removes drift but leaves the reweighting error. \citet{zhang2026kl} bounds this error by the square root of the KL
between the sampler and the trainer, so it grows with how far the trainer moves from the sampler before fresh data
arrives. We call this \emph{distance} and measure it with the KL between the two. To find when SC alone stays stable,
we vary batch size and staleness and test whether importance
sampling or a KL penalty helps when it does not.

\subsection{Experimental Setup}
\label{sec:setup}

We train Qwen3.5-0.8B-Base on GSM8K \citep{cobbe2021gsm8k} for 640 steps in SkyRL \citep{skyrl} with vLLM sampling
\citep{kwon2023vllm}, and check the main results on Qwen3.5-4B-Base with DAPO-Math-17k \citep{dapo}. Each optimizer
step uses 32 to 1,024 responses (16 to 128 for 4B). We sample 8 responses per problem and compute the advantage as the
reward minus the group mean, without standard-deviation scaling \citep{liu2025drgrpo}. \Cref{app:config} lists the
fixed settings.

\begin{figure}[t]
  \centering
\begin{tikzpicture}[x=0.66cm, y=0.6cm, font=\small, >={Stealth[length=3.5pt]}]
  \node[anchor=east, text=qblue] at (-0.25, 2) {Sampler};
  \node[anchor=east, text=porangedark] at (-0.25, 0) {Trainer};
  \node[anchor=base east, text=ink2] at (-0.25, -1.55) {Staleness};
  \draw[panelline, line width=0.8pt] (0.5, 0) -- (17.2, 0);
  \foreach \k in {0,...,15} {
    \fill[qblue!30, rounded corners=0.6pt] (\k + 0.07, 1.65) rectangle (\k + 0.93, 2.35);
    \draw[->, black!30] (\k + 0.5, 1.55) -- (\k + 0.5, 0.25);
    \fill[porange] (\k + 0.5, 0) circle (2.4pt);
    \node[anchor=base, text=ink2, font=\scriptsize] at (\k + 0.5, -1.55) {\k};
  }
  \node[font=\scriptsize] at (0.5, -0.6) {$\theta_0$};
  \node[font=\scriptsize] at (15.5, -0.6) {$\theta_{15}$};
  \fill[porange] (17.2, 0) circle (2.4pt);
  \node[font=\scriptsize] at (17.2, -0.6) {$\theta_{16}$};
  \draw[decorate, decoration={brace, amplitude=4pt}, ink2] (0.07, 2.6) -- (15.93, 2.6)
    node[midway, above=5pt, font=\scriptsize, text=inkgray] {rollout 1: 16 mini-batches of $B$ responses, all sampled with $\theta_0$};
  \fill[qblue!65, rounded corners=0.6pt] (16.6, 1.65) rectangle (17.8, 2.35);
  \node[font=\scriptsize, above, text=inkgray] at (17.2, 2.4) {rollout 2};
  \draw[->, qblue, dashed] (17.2, 0.25) -- (17.2, 1.55) node[midway, right, font=\scriptsize] {sync};
\end{tikzpicture}%
%
  \vspace{-1.7pt}
  \caption{\textbf{How staleness is controlled.} One rollout sampled with the starting weights $\theta_0$ feeds 16
  trainer steps, so mini-batch $k$ is used by $\theta_k$ and is $k$ steps stale. The sampler then syncs to
  $\theta_{16}$.}
  \label{fig:staleness}
\end{figure}
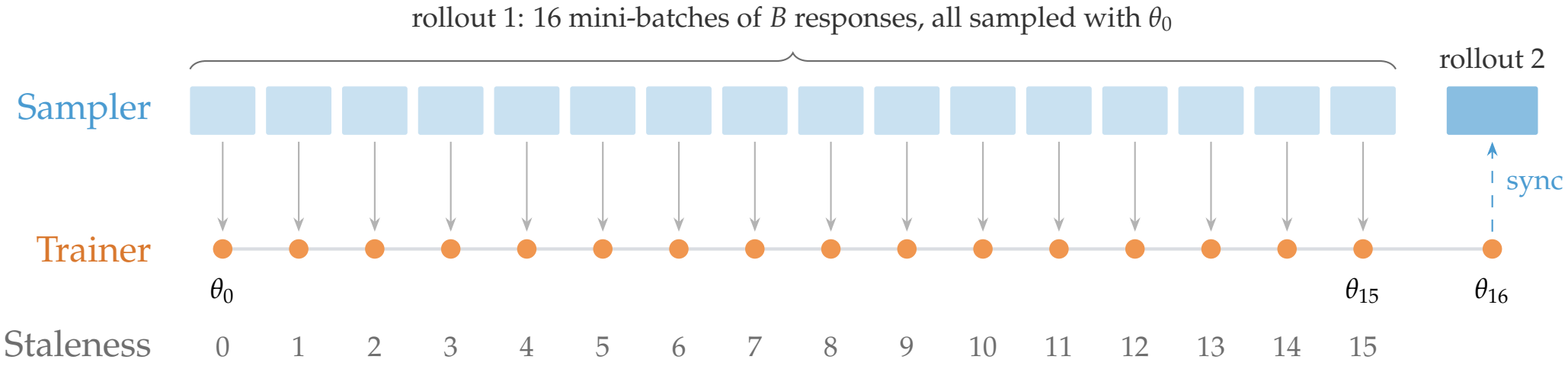

\paragraph{Controlling staleness.} We emulate staleness in a synchronous loop (\Cref{fig:staleness}). Each rollout, the
responses sampled between two weight syncs, is split into $N$ mini-batches of $B$ responses (the batch size), with one
SGD step on each. The last mini-batch is $N - 1$ steps stale, and we name each setting by this maximum staleness, so
$N = 64$ is staleness 63 and $N = 1$ has no staleness, which we call on-policy. The corrections use the log-probabilities
that the sampler recorded, so they also see the train--inference mismatch of real asynchronous RL.

\paragraph{Optimizer.} We use plain SGD rather than Adam. Adam normalizes the update of each parameter, so changing the
batch size would change the effective step size as well as the noise. With SGD and the loss averaged over the batch,
only the noise changes.

\paragraph{What we measure.} We plot the training reward of each rollout at the step where it was sampled. Gray dashed
curves are on-policy runs with the same batch size and learning rate. A collapse ($\times$) is the first rollout with
reward below 1\%, and we call a run unstable if its reward ever drops below half of its starting level. End reward averages the last three rollouts. All full 0.8B runs take 640 steps, so a larger batch
also sees more samples. For 4B, we evaluate the final checkpoints on AIME 2024 and 2025 (16 samples per problem) and
MATH-500 \citep{lightman2023verify}.

\section{Where SC Works and Where It Breaks}
\label{sec:sc_stable}

We first test SC and importance sampling side by side in one setting (\Cref{sec:grid}), then make the batch larger
(\Cref{sec:large}), and then make the data older and the batch smaller (\Cref{sec:small}).

\subsection{Removing Drift: Comparing SC and Importance Sampling}
\label{sec:grid}

\begin{table}[H]
  \vspace{-8pt}
  \centering
  \caption{\textbf{Comparing SC and importance sampling} for 0.8B on GSM8K at staleness 15 and batch 64.
  \cmark{} trains to the end of the run, and \xmark{} collapses, with the cause and the collapse step in parentheses. The starred run is
  the same estimator as vanilla IS.}
  \label{tab:grid}
  \small
  \setlength{\tabcolsep}{3pt}
  \resizebox{\linewidth}{!}{%
  \begin{tabular}{@{}lllll@{}}
    \toprule
     & No IS & Vanilla IS & TIS ($C = 2$) & MIS ($[0.2, 5]$) \\
    \midrule
    Without SC & \xmark{} drift (16) & \xmark{} extreme weights (416) & \xmark{} residual drift (288) & \xmark{} residual drift (384) \\
    With SC & \cmark{} trains to the end & \xmark{} extreme weights$^*$ (416) & \cmark{} trains to the end & \cmark{} trains to the end \\
    \bottomrule
  \end{tabular}%
  }
\end{table}

We start with batch 64 and a maximum staleness of 15. \Cref{tab:grid} runs four variants (no IS, vanilla IS, TIS
with $C = 2$, and MIS on $[0.2, 5]$), each with and without SC. \Cref{fig:hero}a--b shows their training curves.

\paragraph{Without SC, all four runs collapse.} No IS keeps all of the drift, TIS and MIS leave residual drift on the
tokens they truncate or mask, and vanilla IS fails from extreme weights instead (\Cref{sec:weights}).

\paragraph{With SC, SC alone, SC + TIS, and SC + MIS train to the end.} SC + vanilla IS, starred in \Cref{tab:grid}, collapses
exactly like vanilla IS, from extreme weights rather than drift (\Cref{sec:weights}). It is the same estimator as
vanilla IS (\Cref{sec:corrections}). SC + MIS matches SC alone at 78\%, and SC + TIS reaches 76\%. In this setting, SC alone is enough.

\subsection{Large Batches: SC Alone Keeps Up with On-Policy Training}
\label{sec:large}

At batch 64, vanilla IS still collapses. We now raise the batch to 512 at the same staleness and ask
whether that keeps all four variants stable. \Cref{fig:hero}b--c shows that a larger batch stabilizes all four. At
batch 512, they all keep up with on-policy to the end (SC + MIS at 85\%), while at batch 64 the curves are noisy and
vanilla IS collapses. Without SC, TIS alone and MIS alone also train to the end at batch 512
(84\% and 85\%), because their weights almost never reach the cap or the mask.
\Cref{sec:small} shows the same pattern on 4B at batch 128.

\begin{figure}[t]
  \centering
  \includegraphics[width=\linewidth]{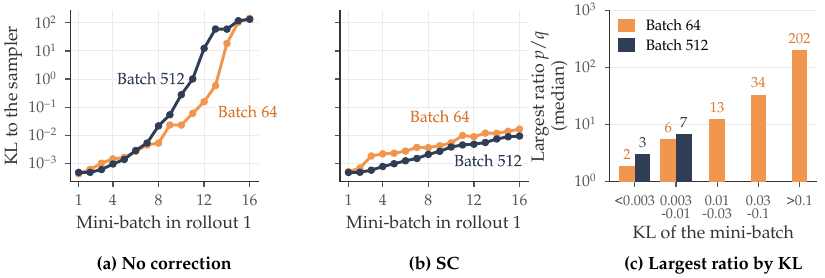}%
  \caption{\textbf{A larger batch keeps the trainer close only once drift is removed.} 0.8B on GSM8K at staleness 15.
  (a, b) KL to the sampler on each mini-batch of the first rollout, without correction and with SC, at batch 64 and
  512. (c) The median of the largest ratio $p/q$ in each mini-batch, grouped by its KL to the sampler, pooled over the
  vanilla IS, SC alone, and SC + TIS runs.}
  \label{fig:batch_kl}
\end{figure}

The larger batch works by shrinking the distance. With less noise per step, the trainer does not move away from the
sampler by chance. An 8$\times$ larger batch lowers the median KL about 8$\times$, and truncation almost never
triggers. The weights also stay small close to the sampler (\Cref{fig:batch_kl}c). The largest ratio grows from about 2
to about 200 as the KL of a mini-batch grows, and batch-512 mini-batches never reach the three farthest groups.
\Cref{sec:distance} explains why the drop in KL is so close to 8$\times$.

A larger batch helps only once drift is removed (\Cref{fig:batch_kl}a--b). Without correction, the KL runs away within
the first rollout at batch 512 just as at batch 64. Drift pushes every step in the same direction, and a larger batch
averages away only random noise. With SC, the KL stays small at both, and batch 512 ends the rollout at about half the
KL of batch 64.

\subsection{High Staleness and Small Batches: SC Alone Can Break}
\label{sec:small}

\begin{figure}[t]
  \centering
  \includegraphics[width=\linewidth]{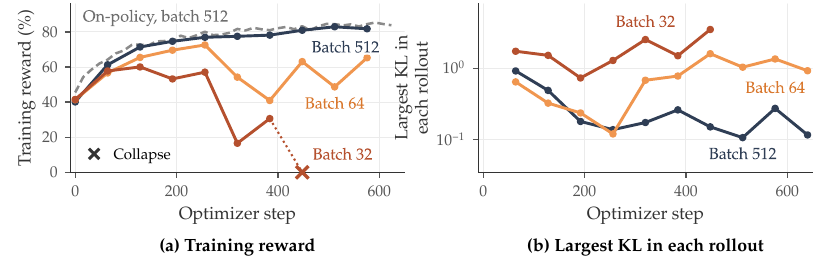}%
  \caption{\textbf{SC alone at staleness 63} for 0.8B on GSM8K, at batch 32, 64, and 512. (a) Training reward. (b) The
  largest KL in each rollout (log scale). The
  figure shows seed 1, and \Cref{tab:seeds63} lists seeds 2 and 3 at batch 32 and 64.}
  \label{fig:sc_far}
\end{figure}

Next we move to the opposite regime, with older data and smaller batches. At high staleness the trainer takes many steps
on the same data and moves far from the sampler, and that distance is what can break SC. We run SC alone at staleness
63, so each rollout feeds 64 mini-batches, with batches of 32, 64, and 512 (\Cref{fig:sc_far}).

\begin{figure}[t]
  \centering
  \includegraphics[width=\linewidth]{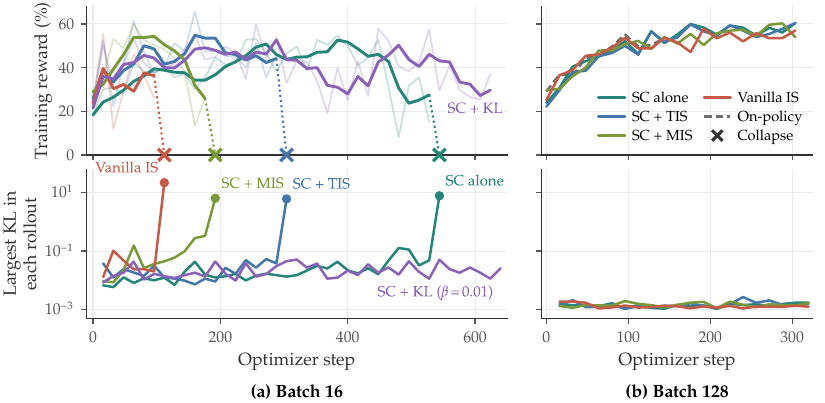}%
  \caption{\textbf{Qwen3.5-4B-Base on DAPO-Math-17k} at staleness 15 and learning rate 0.033, at (a) batch 16 and
  (b) batch 128. The top row shows training reward (at batch 16, 3-rollout moving averages over faint raw traces),
  and the bottom row shows the largest KL in each rollout. SC + KL penalty
  uses $\beta = 0.01$ (\Cref{sec:kl_penalty}). At batch 128 the runs take 320 steps and on-policy takes 160.
  Each method is shown with seed 1, and \Cref{tab:seeds4b} in \Cref{app:seeds} lists all seeds at batch 16 (including
  TIS and MIS without SC).}
  \label{fig:4b}
\end{figure}

\Cref{fig:sc_far}a shows that SC alone keeps up with on-policy at batch 512 but breaks at smaller batches. Batch 32
collapses at step 448. Batch 64 trains to the end, but its last three rollouts
average 14 points below its best. With three seeds, SC alone collapses in two of three at both batch 32 and
batch 64, and the third seed at batch 32 ends at 8\% (\Cref{tab:seeds63}). In \Cref{fig:sc_far}b, the
smaller the batch, the higher the largest KL in each rollout. The same holds on a larger model and harder data: 4B on
DAPO-Math-17k at staleness 15, where we also compare the same methods (\Cref{fig:4b}).

The 4B runs show the same pattern (\Cref{fig:4b}). At batch 16, every run without a KL penalty collapses or degrades
after a sharp KL spike (\Cref{tab:seeds4b} in \Cref{app:seeds}). At batch 128, all variants keep up with on-policy and
roughly double the base AIME average (34--37\% vs.\ 15.4\%, \Cref{tab:eval4b}). In both models, failures come with a
sharp rise in the KL to the sampler (\Cref{app:seeds}), and a larger batch keeps that KL small. Why does the batch
matter so much, and does it always help?

\begin{table}[t]
  \centering
  \caption{\textbf{Evaluation of the final 4B checkpoints} (\%), on DAPO-Math-17k at staleness 15 and batch 128 unless
  noted. Each AIME score averages 16 samples per problem from one training seed per method. On-policy runs 160 steps and
  the others 320. The batch-16 runs without a KL penalty collapse or degrade and are not evaluated.}
  \label{tab:eval4b}
  \small
  \begin{tabular}{@{}lcccc@{}}
    \toprule
    Run & AIME 2024 & AIME 2025 & \textbf{AIME Avg} & MATH-500 \\
    \midrule
    Base model & 15.6 & 15.2 & \textbf{15.4} & 64.1 \\
    \midrule
    \multicolumn{5}{@{}l}{\emph{Batch 128 (all match on-policy)}} \\
    On-policy & 36.9 & 30.6 & \textbf{33.8} & 72.7 \\
    Vanilla IS & 41.3 & 29.8 & \textbf{35.6} & 73.3 \\
    SC alone & 41.7 & 32.1 & \textbf{36.9} & 74.0 \\
    SC + TIS & 36.3 & 31.9 & \textbf{34.1} & 74.8 \\
    SC + MIS & 40.8 & 33.1 & \textbf{37.0} & 73.7 \\
    \midrule
    \multicolumn{5}{@{}l}{\emph{Batch 16 (prevents collapse, stalls learning)}} \\
    SC + KL penalty ($\beta = 0.01$) & 21.3 & 21.3 & \textbf{21.3} & 63.1 \\
    \bottomrule
  \end{tabular}
\end{table}

\section{Why SC Fails: Noise and Learning in the Distance}
\label{sec:distance}

To understand why the batch matters so much, we split the distance into two parts. Gradient noise moves the trainer in
a random direction at each step, and a larger batch averages it away. The learning signal moves it in the same
direction at every step, so on stale data it keeps adding up. This accumulation is the learning process itself, and it
remains at any batch size.

\paragraph{Definition.} We measure distance with the per-token KL, $\KL(q \,\|\, p_k)$, between the policy $q$ of the
sampler and the policy $p_k$ of the trainer after $k$ steps of a rollout. We estimate it on the sampled tokens as the
mean of $w - 1 - \log w$, with $w = p/q$ \citep{schulman2020kl}. It starts near zero and grows with each step.

\paragraph{Signal and noise.} Each gradient estimate is $\hat g_i = g + \varepsilon_i$. The signal $g = \E[\hat g_i]$
is the direction all batches agree on. The noise $\varepsilon_i$ is specific to the current batch, with zero mean and
variance proportional to $1/B$. Each SGD step moves the parameters by $-\eta\, \hat g_i$, so after $k$ steps they have
moved by
\begin{equation}
\theta_k - \theta_0 \;=\; -\eta \Big( \underbrace{k\, g}_{\text{signal: grows like } k}
\;+\; \underbrace{\varepsilon_1 + \cdots + \varepsilon_k}_{\text{noise: grows like } \sqrt{k}} \Big).
\label{eq:displacement}
\end{equation}
The signal adds up in one direction, so it grows like $k$. The noise partly cancels across steps, so it grows only like
$\sqrt{k}$. The KL grows roughly with the square of this displacement, so it splits into two terms
(\Cref{app:two_terms}):
\begin{equation}
\KL_k \;\approx\; c_{\text{noise}} \, \frac{\eta^2 k}{B} \;+\; c_{\text{signal}} \, \eta^2 k^2,
\label{eq:kl_two_terms}
\end{equation}
where $c_{\text{noise}}$ is set by the gradient variance and $c_{\text{signal}}$ by the size of the signal.

\begin{table}[t]
  \centering
  \caption{\textbf{What each setting does} to the two terms of \Cref{eq:kl_two_terms}, and what it costs.}
  \label{tab:settings}
  \small
  \begin{tabular}{@{}llll@{}}
    \toprule
    Setting & Noise term & Signal term & Cost \\
    \midrule
    Larger batch $B$ & \cmark{} shrinks as $1/B$ & \xmark{} unchanged & more samples per step \\
    Lower learning rate $\eta$ & \cmark{} shrinks as $\eta^2$ & \cmark{} shrinks as $\eta^2$ & less learning per step \\
    Less staleness $k$ & \cmark{} shrinks as $k$ & \cmark{} shrinks as $k^2$ & more frequent sampler syncs \\
    \bottomrule
  \end{tabular}
\end{table}

\paragraph{What each setting does.} Batch size, learning rate, and staleness act on the two terms differently, and
each has its own cost (\Cref{tab:settings}). At large enough staleness, the signal term dominates, so less staleness
helps most and a larger batch least. The two terms are also not equally useful. Distance from noise brings no learning,
while distance from the signal comes from learning itself. A larger batch removes only the first, and the other two
settings shrink both.

\begin{figure}[t]
  \centering
  \includegraphics{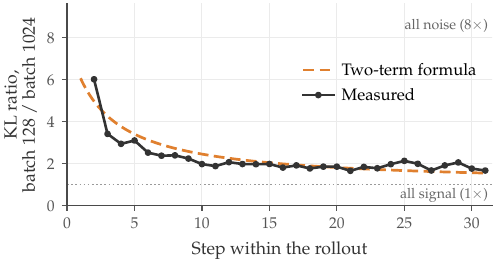}%
  \caption{\textbf{KL at batch 128 divided by KL at batch 1024} at each step of the rollout, for 0.8B on GSM8K with SC
  alone at staleness 31. Each point uses the KL added since the start of the rollout, averaged geometrically over six
  runs per batch (three seeds, each run twice). The dashed curve is \Cref{eq:kl_two_terms}, with coefficients fitted on
  other runs.}
  \label{fig:batch_ratio}
\end{figure}

\paragraph{Testing the formula.} \Cref{tab:settings} says that a larger batch shrinks only the noise term, so we can
test \Cref{eq:kl_two_terms} by changing the batch alone. If the KL were all noise, an 8$\times$ larger batch would cut
it 8$\times$. If it were all signal, the larger batch would not change it. We run one rollout at batch 128 and one at
batch 1024, and \Cref{fig:batch_ratio} plots the ratio of their KLs at every step. The ratio starts near 6, so while
the data is still fresh, most of the KL is noise. By the last step it falls below 2, because the signal has piled up
and a larger batch cannot remove it. The two-term formula, fitted on other runs, predicts the same decline. A larger
batch therefore helps least on the stalest mini-batches, where the KL is largest.

\section{What Helps When SC Fails}
\label{sec:fixes}

SC alone breaks once the trainer moves far from the sampler, that is, once the largest KL in a rollout grows large. We
compare three ways to rescue it: changing the settings that set this distance (\Cref{sec:source}), adding importance
weights (\Cref{sec:weights}), and adding a KL penalty that pulls the trainer back (\Cref{sec:kl_penalty}).

\subsection{Training Settings: Control the Distance at the Source}
\label{sec:source}

\begin{figure}[t]
  \centering
  \includegraphics[width=\linewidth]{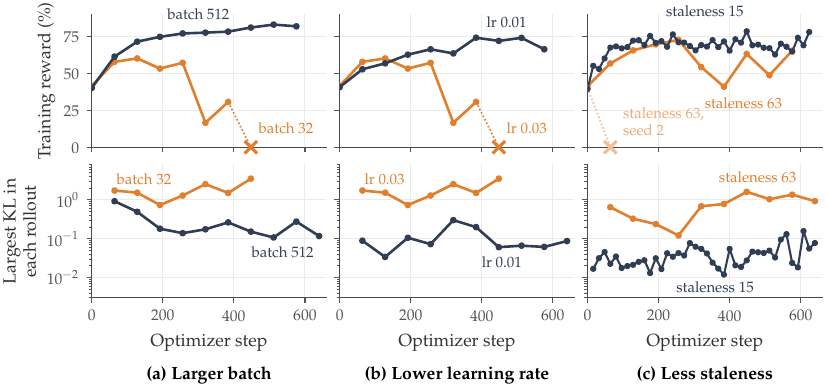}%
  \caption{\textbf{SC alone, rescued by changing one setting,} for 0.8B on GSM8K. The top row shows training reward,
  and the bottom row shows the largest KL in each rollout. (a) Batch 32 and 512 at staleness 63 and learning rate 0.03.
  (b) Learning rate 0.03 and 0.01 at staleness 63 and batch 32. (c) Staleness 63 and 15 at batch 64 and learning rate
  0.03.}
  \label{fig:rescue}
\end{figure}

The most direct fix is to change the settings that set the distance. Starting from a run where SC alone breaks,
\Cref{fig:rescue} changes one setting at a time. Each change keeps the largest KL in every rollout far below that of the
starting run (bottom row), and SC alone then trains to the end. A larger batch, a lower learning rate, and less staleness each rescue SC, by different amounts.

\paragraph{Larger batch.} In the first rollout, going from batch 32 to 512 only halves the largest KL (1.7 to 0.9).
Training has just begun, the learning signal is strong, and about half of the KL comes from it. Later in training the
signal weakens and most of the KL is noise, so the same change cuts it about 9$\times$ (1.6 to 0.18).

\paragraph{Lower learning rate.} Cutting it to a third lowers the KL by more than an order of magnitude, whatever the KL
is made of.

\paragraph{Less staleness.} It is the main fix for very old data. Going from staleness 63 to 15 at batch 64 cuts the KL
by more than the square of the ratio (about 18$\times$), and SC trains to the end (\Cref{fig:rescue}c).

\begin{table}[t]
  \centering
  \caption{\textbf{KL ratio in the first rollout at staleness 63,} measured and, in parentheses, predicted by
  \Cref{eq:kl_two_terms}, at three steps of the rollout.}
  \label{tab:kl_ratio}
  \small
  \begin{tabular}{@{}lccc@{}}
    \toprule
    KL ratio & Step 4 & Step 16 & Step 63 \\
    \midrule
    Batch 32 / batch 512 & 7.0$\times$ (9.5$\times$) & 3.8$\times$ (4.7$\times$) & 2.1$\times$ (2.1$\times$) \\
    Learning rate 0.03 / 0.01 & 8.3$\times$ (9$\times$) & 16$\times$ (9$\times$) & 33$\times$ (9$\times$) \\
    \bottomrule
  \end{tabular}
\end{table}

The two-term formula assumes that the gradient and the curvature stay fixed within a rollout, so it predicts these
reductions well while the trainer stays close to the sampler (\Cref{tab:kl_ratio}). After many steps on the same data
at learning rate 0.03, the KL grows faster than the formula allows, so a lower learning rate or less staleness helps
even more than predicted (\Cref{app:faster}).

\subsection{Importance Weights: Not Always Safer}
\label{sec:weights}

Another option is to add importance weights on top of SC, to correct the reweighting error that SC leaves. With full
weights, SC has nothing left to do. Vanilla IS already removes drift in expectation, and SC + vanilla IS is the same
estimator as vanilla IS (\Cref{tab:grid}). Weights on top of SC are therefore truncated, as in TIS, and SC centers with
the same truncated weights so that drift stays out. TIS does two things: it truncates the large weights and keeps the
small ones. MIS bounds the weights by masking instead. It keeps weights up to 5 and drops the tokens outside
$[0.2, 5]$, where TIS caps every weight at 2.

\begin{figure}[t]
  \centering
  \includegraphics[width=\linewidth]{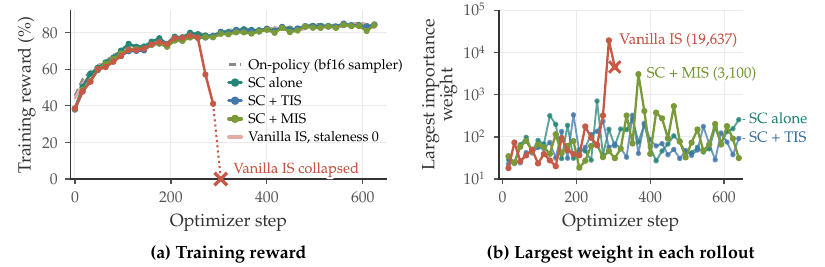}%
  \caption{\textbf{Vanilla IS, SC alone, SC + MIS, and SC + TIS with an fp8 sampler,} for 0.8B on GSM8K at batch 512 and
  staleness 15 unless noted. (a) Training reward. (b) The largest importance weight in each rollout, which SC alone
  only logs. The sampler runs weights and activations in fp8 and keeps the KV cache in bf16. Storing the KV cache in fp8
  as well changes little, because only 6 of the 24 layers of the model use attention.}
  \label{fig:fp8}
\end{figure}

\begin{figure}[t]
  \centering
  \includegraphics[width=\linewidth]{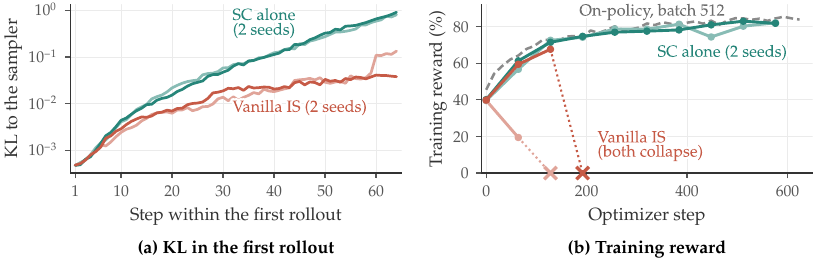}%
  \caption{\textbf{SC alone against vanilla IS,} for 0.8B on GSM8K at staleness 63 and batch 512, with two seeds each.
  (a) KL to the sampler in the first rollout. (b) Training reward.}
  \label{fig:stale63_is}
\end{figure}

\paragraph{Why truncate the large weights.} A token gets a large weight when the trainer gives it much more probability
than the sampler did. Untruncated, such weights break training even when the mismatch is small. In \Cref{fig:fp8}, the
sampler runs in fp8 and the trainer in bf16. With a bf16 sampler in the same setting, vanilla IS trains to the end
(\Cref{fig:hero}c). The fp8 rounding adds only a small mismatch, yet one weight jumps to nearly 20,000
(\Cref{fig:fp8}b) and vanilla IS collapses, while SC alone, SC + TIS, and SC + MIS all train to the end
(\Cref{fig:fp8}a), with SC + MIS reaching 84\% after masking a peak weight of 3,100. With older
data, vanilla IS collapses even while it stays 10$\times$ closer to the sampler than SC alone (\Cref{fig:stale63_is}).

\begin{figure}[t]
  \centering
  \includegraphics[width=\linewidth]{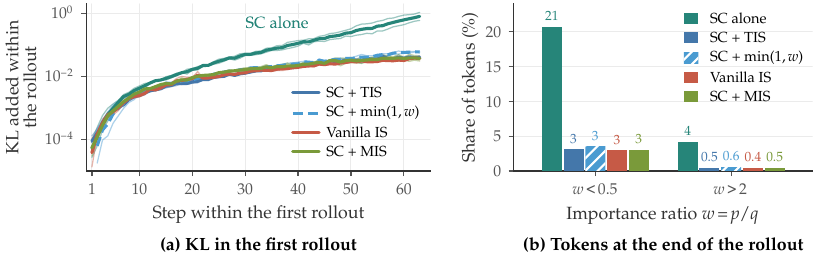}%
  \caption{\textbf{SC alone, SC + TIS, SC + $\min(1, w)$,  vanilla IS, and SC + MIS in the first rollout,} for 0.8B on GSM8K at
  staleness 63 and batch 512, with two seeds each. (a) KL added within the rollout. Thin lines are seeds, and thick
  lines their geometric mean. (b) The share of tokens with $w < 0.5$ or $w > 2$ at the end of the rollout.}
  \label{fig:lowend_first}
\end{figure}

\paragraph{What the small weights keep.} IS multiplies the update of each token by its weight $w = p/q$. Once the
trainer gives a token less probability than the sampler, $w < 1$, and every further push on that token shrinks with
$w$. SC does not reweight tokens, so it keeps pushing them down at full strength and they sink further below the
sampler. In \Cref{fig:lowend_first}b, SC alone ends with 21\% of tokens below $w = 0.5$, against 3\% for vanilla IS.
Adding only this scaling to SC, by multiplying the terms with negative advantage by $\min(1, w)$, brings the KL down
more than tenfold, to where SC + TIS and vanilla IS end (\Cref{fig:lowend_first}a). This missing scaling is what moves
SC alone so far. MIS keeps the small weights as well. With weights up to 5, SC + MIS ends the first rollout at
a KL of 0.031 and 0.046 in its two seeds, level with 0.040 and 0.042 for SC + TIS.

\begin{figure}[t]
  \centering
  \includegraphics[width=\linewidth]{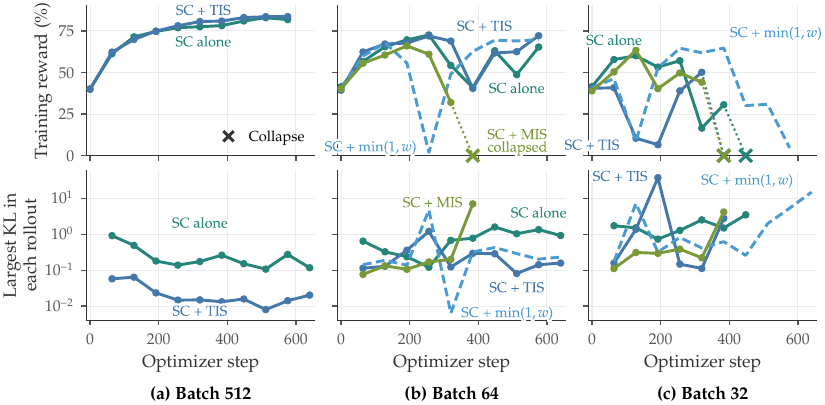}%
  \caption{\textbf{SC alone, SC + TIS, SC + $\min(1, w)$, and SC + MIS over whole runs,} for 0.8B on GSM8K at staleness 63 with
  (a) batch 512, (b) batch 64, and (c) batch 32, seed 1. The top row shows training reward, and the bottom row shows
  the largest KL in each rollout. SC + $\min(1, w)$ and SC + MIS were not run at batch 512. SC + MIS at batch 32 is
  seed 2, and \Cref{tab:seeds63} in \Cref{app:seeds} lists three seeds of every method at batch 32 and 64.}
  \label{fig:lowend_runs}
\end{figure}

\begin{figure}[t]
  \centering
  \includegraphics[width=\linewidth]{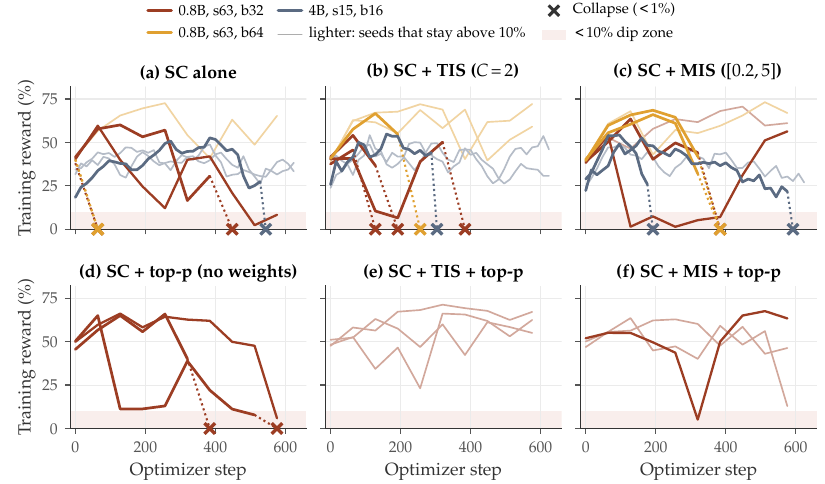}%
  \caption{\textbf{All three seeds across the high-distance settings,} one panel per method and one color per setting
  (0.8B at staleness 63 with batch 32 or 64, and 4B at staleness 15 with batch 16, using 3-rollout moving averages on
  4B). Seeds that collapse or dip below 10\% are drawn at full strength, and lighter lines are seeds that stay above
  10\%. Crosses mark collapses below 1\%, and the shaded band marks the $< 10\%$ dip zone. Even the non-collapsing
  SC + TIS + top-p seeds fluctuate sharply (dropping as low as 23\%). Per-seed numbers appear in
  \Cref{tab:seeds4b,tab:seeds63}, \Cref{app:seeds}.}
  \label{fig:multiseed}
\end{figure}

\paragraph{Bounded weights shrink KL, but do not stop small-batch collapse.} Bounding weights prevents extreme-weight
crashes and keeping $w < 1$ shrinks rollout KL tenfold. At large batches, SC + TIS and SC + MIS match SC alone, though
the SC paper finds SC + TIS ahead at batch 512 \citep{marek2026}. Far from the sampler, however, all three are often unstable. Across nine runs each (three seeds in each of 0.8B at
staleness 63 with batch 32 and 64, and 4B at batch 16), SC alone is unstable in 7, SC + TIS in 5, and SC + MIS in 7
(\Cref{fig:multiseed}, \Cref{fig:lowend_runs}, with per-seed details
in \Cref{app:seeds}). Within-rollout logs show why: in the collapsed runs, KL and the share of tokens with $w < 0.5$
climb for 9--11 steps under normal gradient norms as probability mass leaks into the vocabulary tail and entropy
explodes (1.3--8.9). Extreme weights appear only afterward as a by-product.

\begin{figure}[t]
  \centering
  \includegraphics[width=\linewidth]{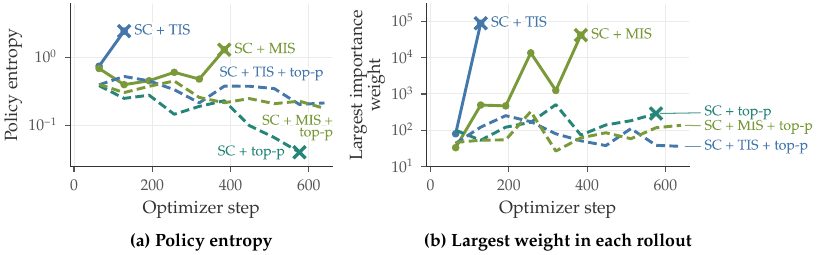}%
  \caption{\textbf{SC + TIS and SC + MIS with and without top-p sampling and mask replay,} for 0.8B on GSM8K at
  staleness 63 and batch 32. Solid lines run without top-p (SC + TIS seed 3, SC + MIS seed 2), and dashed lines sample
  from the top-p set ($p = 0.95$, seed 1) with no weight, TIS, or MIS. Crosses mark collapse. \Cref{fig:multiseed} and
  \Cref{tab:seeds63} (\Cref{app:seeds}) show training reward across all seeds. (a) Policy entropy: without top-p,
  entropy blows up before collapse, while top-p blocks blow-up but can drive entropy down instead. (b) Largest
  importance weight in each rollout.}
  \label{fig:topp}
\end{figure}

\paragraph{Top-p with mask replay blocks entropy explosion but can hurt reward.} \citet{modal2026} pairs SC + MIS with top-p
sampling ($p = 0.95$) and mask replay, which restricts updates to the nucleus of 2--5 tokens and gives zero gradient
outside it. Paired with TIS or MIS, this blocks the leak into the tail and avoids the sudden KL jump in all six runs at
staleness 63 and batch 32 (\Cref{fig:topp,fig:multiseed}). Top-p still needs importance weights, since SC + top-p
alone is unstable in all three seeds. Even with weights, it does not make training safe. SC + MIS + top-p is unstable
in two of three seeds. One dips to 5.1\% mid-run, and another falls from 64\% to 13\% at the end, at a low KL of
0.31, as entropy collapses to 0.18 and responses near the 4,096-token cap. SC + TIS + top-p has one seed that drops
from 48\% to 23\% (\Cref{fig:multiseed}). Top-p also changes what is trained, because tokens outside the nucleus get
no gradient.

\subsection{KL Penalties: Stability and Performance Trade-offs}
\label{sec:kl_penalty}

The last option is a KL penalty. Instead of changing the source, it adds a pull back toward the sampler that grows with
the distance (\Cref{app:spring}). That pull acts on every move, whether from noise or from learning, so a strong
penalty also holds back learning. Can it beat a lower learning rate?

\begin{figure}[t]
  \centering
  \includegraphics[width=\linewidth]{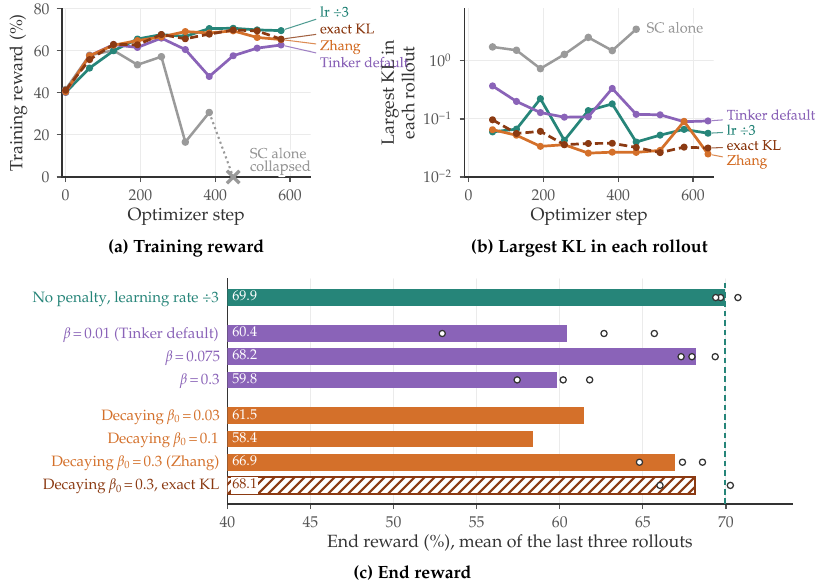}%
  \caption{\textbf{KL penalties against a lower learning rate,} for 0.8B on GSM8K at staleness 63 and batch 32 with SC
  on. (a, b) Training reward and the largest KL in each rollout for SC alone, the Tinker default, the schedule of
  \citet{zhang2026kl} with a one-token and an exact KL, and the lower learning rate. (c) The end reward. Purple bars
  use a constant $\beta$, and orange bars use a $\beta$ that decays with token age. The hatched bar uses the exact KL
  over the top 32 tokens of the sampler instead of a one-token estimate. Dots are individual seeds. Bars with dots
  average three seeds, or two for the exact KL, and the other bars show one seed. Lines in (a, b) average the same seeds.
  In (a, b), ``lr $\div$ 3'' is the lower learning rate and ``exact KL'' is the decaying schedule with the exact KL.}
  \label{fig:kl_penalty}
\end{figure}

\Cref{fig:kl_penalty} compares penalties of different strengths with lowering the learning rate, at batch 32 and
staleness 63, where SC alone collapses. The measured KL tells us how far to lower it. The largest KL in each rollout is
about 1.6 here, against about 0.18 for SC alone at batch 512, which trains to the end. Since the KL grows with the
square of the learning rate, closing that ninefold gap takes a third of the step. With the learning rate cut to a
third, the largest KL falls about twentyfold, and SC trains to the end in all three seeds.

\paragraph{Every penalty stops the collapse, but only a tuned one comes close to the lower learning rate.} No penalty
collapses in any of its seeds. Starting from Tinker's default ($\beta = 0.01$, tuned for Adam rather than SGD), the
penalty is too weak here: it leaves the KL high and ends at 60\%, against 70\% for the lower learning rate. A strong
penalty ($\beta = 0.3$) keeps the KL lowest, yet also ends at 60\%, because it holds back learning. Only
$\beta = 0.075$, in between, comes close, at 68\%.

\paragraph{A penalty that decays with token age does no better.} We also ran the schedule from \citet{zhang2026kl},
which weakens the penalty as $\beta_0/\sqrt{\text{age}}$ (orange in \Cref{fig:kl_penalty}c). It helps over a constant
penalty of the same starting strength, and the best schedule, $\beta_0 = 0.3$ with the exact KL, ends at 68\%, below
the lower learning rate. \citet{zhang2026kl} and StableReinforce both estimate the KL from the sampled token alone. With SC, the
exact KL can be computed over the tokens that SC already records instead, so it comes almost free. In our runs these
are the top 32 tokens of the sampler, and the exact KL lifts the decaying schedule with $\beta_0 = 0.3$ from 66.9 to
68.1 on average over seeds. \Cref{app:lr_vs_penalty} discusses why a lower learning rate matches or beats a tuned penalty.

\paragraph{On 4B, the same starting penalty holds back final performance.} Using that same starting value ($\beta = 0.01$,
Tinker's Adam default) on DAPO-Math at batch 16 (purple in \Cref{fig:4b}a), SC trains to the end in all three seeds,
with training reward rising to 57--62\% before drifting down to 27--46\% (\Cref{tab:seeds4b}). Seed 1 scores 21.3\% on
both AIME sets, well below the batch-128 runs (\Cref{tab:eval4b}). Because $\beta = 0.01$ was tuned for a different
optimizer and setup, the same value that is too weak on 0.8B holds back learning on 4B, showing that $\beta$ has to be
tuned for each setup.

\begin{samepage}
\paragraph{Does the choice of reference policy matter?} So far, we have penalized the KL between the trainer
and the sampler. \mbox{\citet{venkatraman2026}} pairs TIS with a reverse-KL penalty toward an exponential moving
average (EMA) of the trainer's own weights. The two penalties constrain different distances. Within a rollout,
the policy that generated the data stays fixed, while the EMA moves with every trainer update. The trainer
can therefore stay close to its EMA even as it moves away from the sampler.

In our runs, the EMA penalty alone collapses as quickly as no correction. With TIS and $\beta = 0.01$, it reaches
81\% training reward at staleness 15 and batch 64, above the 76\% of SC + TIS. At staleness 63 and batch 32,
all three strengths of the EMA penalty with TIS collapse by step 128, while SC with a penalty toward the sampler
trains to the end in all three seeds (\mbox{\Cref{app:ema}}).

\end{samepage}

\section{Open Questions and Related Work}
\label{sec:open}

\subsection{Open Questions}
\label{sec:open_q}

Several directions remain open, and they matter most for async RL at scale. Letting staleness follow the KL could keep
training stable without giving up throughput. Testing Adam and Muon, which large runs use, would show whether the split
between noise and learning still holds there. Understanding the sudden KL jumps at small batches, mapping the limits of
bounded weights on top of SC, and comparing methods once each is tuned on its own would make these findings more complete.

\paragraph{Can staleness follow the KL instead of a fixed schedule?} Async systems usually fix staleness in advance for
throughput. In our runs, the largest KL in a rollout rises before SC collapses, and the last steps of a rollout add most
of it. A sampler that syncs early only when this KL grows too large would give up throughput only when training needs
it. How much throughput that costs, and which threshold to use, we have not tested.

\paragraph{What starts the entropy blow-up at small batches?} \Cref{sec:weights} shows that small-batch collapses under
SC + TIS and SC + MIS begin with a multi-step leak of probability mass into the vocabulary tail rather than a single
extreme weight, and that top-p mask replay blocks this leak at the cost of occasional entropy collapse. What triggers
that initial tail leak at small batches, and whether a lighter intervention can stop it without truncating the
vocabulary, remain open.

\paragraph{Where are the limits of SC + TIS and SC + MIS?} TIS and MIS keep the trainer somewhat closer to the sampler
than SC alone, but in our small-batch, high-staleness settings all three are unstable at similar overall rates (five
to seven of nine runs each, though they differ by setting). Between these settings and the stable ones, there may be a range where
this lower KL is enough to keep bounded-weight SC stable while SC alone collapses. Mapping that range, and testing whether pairing bounded weights with top-p mask replay helps or hurts on larger models
and harder reasoning tasks, would show how much they add on top of SC.

\paragraph{How much does SC add once every method is tuned?} Every method in our runs used the same batch size and
learning rate, and a method without SC might do better at other settings. Untruncated IS, for example, collapses at
learning rate 0.03 at staleness 7 and batch 64, but trains to the end at 0.015. A fairer comparison would tune TIS and a
KL penalty on their own, without SC, and compare the best run of each with the best run of SC.

\paragraph{Do the thresholds move under Adam or Muon?} We use SGD so that a larger batch changes only the noise. Adam
rescales every update, which ties the step size to the batch. Muon, which some large runs now use, orthogonalizes each
update, so its step size depends less on the scale of the gradient. Whether the split between noise and learning
survives under either optimizer, and where SC alone then stops being enough, remains to be seen.

\subsection{Related Work}
\label{sec:related}

\paragraph{Truncated importance sampling.} \citet{ionides2008} introduces truncation with a ceiling $\propto \sqrt{n}$.
ACER \citep{wang2017} and V-trace \citep{espeholt2018} use fixed ceilings in deep RL. \citet{yao2025} bring token-level
TIS to LLM RL, and \citet{liu2025flashrl} use it to train with 8-bit samplers. Later work finds that fixed ceilings
mostly truncate low-confidence tokens \citep{yu2026} and that no single ceiling works throughout training
\citep{zhou2026}.

\paragraph{Masked importance sampling and top-p replay.} Modal trains with samplers that differ from the
trainer in precision, accelerator, and kernels \citep{modal2026}, combining SC, MIS, and top-p mask replay at 1,024
responses per update and an average staleness of about 4.

\paragraph{Stability in asynchronous RL.} Our drift decomposition follows \mbox{\citet{marek2026}}.
\mbox{\citet{zhang2026kl}} shows that SC does not bound the KL between the trainer and the sampler and adds a penalty
that decays with staleness. To increase staleness, \mbox{\citeauthor{zhang2026kl}} splits each 64-prompt batch into more mini-batches,
using fewer prompts per update. We vary batch size and staleness independently.
StableReinforce \mbox{\citep{tinkersr,marek2026tweet}} uses a constant penalty.
In concurrent work, \mbox{\citet{mang2026beyond}} find that a state-level KL mask stabilizes SC + TIS and SC + MIS at high staleness. \mbox{\citet{venkatraman2026}} pairs TIS
with a KL penalty toward an EMA of the trainer (\mbox{\Cref{app:ema}}).

\paragraph{Trust regions.} TRPO \citep{schulman2015trpo} and PPO \citep{schulman2017ppo} keep each update near the
policy that collected the data, because the surrogate objective is only reliable there. We split that distance into a
noise part and a signal part. A trust region, like a KL penalty, does not tell them apart.

\paragraph{Batch, noise, and KL.} \citet{mccandlish2018} define the critical batch size via the gradient noise scale.
Our two-term decomposition is its off-policy counterpart. \citet{smith2018bayes} describe SGD noise with a temperature
$\propto \eta / B$. The scaling rule matters. Linear scaling \citep{goyal2017} increases noise with the batch, while
square-root scaling \citep{malladi2022} keeps it constant.

\section{Conclusion}
\label{sec:conclusion}

SC removes drift, but training can still collapse if the trainer moves too far from the sampler. How far it moves
depends on the batch size, learning rate, and staleness. This explains why the same SC + TIS recipe works in
some settings and fails in others.

A larger batch helps by reducing gradient noise. But even with a very large batch, the trainer keeps learning
from data generated by an older policy. The more updates it takes on that data, the further it can move from
the sampler. In this case, lowering the learning rate or collecting fresh data more often helps.

In our experiments, these simple changes stabilized SC where adding TIS or MIS alone did not. Adding top-p
sampling with mask replay prevented entropy blow-up but sometimes caused entropy collapse. A KL penalty also
stabilized training, but even after tuning, it did no better than simply lowering the learning rate.

\section*{Acknowledgments}

This project is built on top of SkyRL \citep{skyrl}. The code is available in our
\href{https://github.com/rl-cookbook/sc-drift-and-distance}{GitHub repository}. We thank Ion Stoica for his valuable
advice. We also thank Souradip Chakraborty, Daanish Khazi, Qiuyang Mang, Yi Pan, Charlie Ruan, Eric Tang, Yichuan Wang,
Minghao Yan, and Chenxiao Yang for helpful discussions and feedback.

\bibliographystyle{colm2026_conference}
\bibliography{references}

\appendix
\clearpage
\section{Derivation of Drift and Reweighting Error}
\label{app:derivation}

Fix a prefix and write the policy of the trainer as a softmax over logits $z$. With respect to the logits,
$\nabla_z \log p(x) = e_x - p$, where $e_x$ is the one-hot vector of token $x$. We work with logit gradients because
they are easy to read. The parameter gradient $\nabla \log p$ used elsewhere differs only by the chain rule through the
logits.

\paragraph{Drift.} On-policy, the score averages to zero, $\E_{x \sim p}[\nabla_z \log p(x)] = p - p = 0$, so the
expected gradient $\E_p[A \nabla_z \log p]$ only says which tokens are better than average. When the data comes from
the sampler $q$, we split each advantage into the mean advantage at the prefix, $\bar A = \E_q[A]$, and the rest. Since
$\E_q[A - \bar A] = 0$,
\begin{align*}
\E_{x \sim q}\big[A\, (e_x - p)\big] &\;=\; \E_{x \sim q}\big[(A - \bar A)\, e_x\big] \;+\; \bar A\,
\E_{x \sim q}[e_x - p] \\
&\;=\; \underbrace{\E_{x \sim q}\big[(A - \bar A)\, e_x\big]}_{\text{learning signal}} \;+\;
\underbrace{\bar A\, (q - p)}_{\text{drift}},
\end{align*}
which is \Cref{eq:drift}. The second term does not depend on which token is better. It points from $p$ toward $q$ and
is scaled by $\bar A$, so the trainer is nudged toward the sampler when the mean advantage at the prefix is positive and
away from it when it is negative. Whether this compounds depends on the sampler. A pull toward a fixed, exact sampler,
as within a rollout, closes the gap. A pull toward a biased copy of the trainer that is synced every step, as with an
fp8 sampler, never settles. Each sync gives the target a fresh bias, so the bias accumulates instead of converging
\citep{marek2026}. A push away from a fixed sampler grows with $q - p$, so the further the trainer has moved, the harder
it is pushed. Score centering subtracts $\E_q[\nabla_z \log p] = q - p$ from every score, which removes exactly this
term.

\paragraph{Reweighting error.} The trainer wants $\E_{x \sim p}[A \nabla \log p(x)]$, but its data comes from $q$.
\Cref{eq:is} rewrites this target as an average over the data of the sampler. Without the weight $w = p/q$, each token
counts with the frequency of the sampler instead of the trainer, and this error grows with the KL between the two
policies. With the weight, the average is correct, but its variance grows with $\E_q[w^2]$.

\section{Training Configuration}
\label{app:config}

\Cref{tab:config} lists the settings shared by all runs.

\begin{table}[H]
  \centering
  \caption{Fixed settings of all runs.}
  \label{tab:config}
  \small
  \begin{tabularx}{\linewidth}{@{}lX@{}}
    \toprule
    Setting & Value \\
    \midrule
    Sampling & 8 responses per problem, temperature 1.0, no top-p or top-k, up to 4,096 tokens \\
    Advantage & reward minus the group mean, without std scaling, as in Dr.~GRPO \citep{liu2025drgrpo} \\
    Optimizer & SGD, one step per mini-batch, loss averaged over the batch \\
    Learning rate & 0.03 for 0.8B unless noted, 0.033 for 4B \\
    Score centering & the top-32 log-probabilities of the sampler, returned by vLLM \\
    Truncated IS & ceiling $C = 2$ \\
    0.8B data & GSM8K, 640 steps \\
    4B data and evaluation & DAPO-Math-17k, evaluated on AIME 2024 and 2025 (16 samples per problem) and MATH-500 \\
    \bottomrule
  \end{tabularx}
\end{table}

\section{Derivation of the Two Terms}
\label{app:two_terms}

Near the sampler, the KL is a quadratic form of the displacement, $\KL \approx \tfrac{1}{2} \Delta\theta^\top F
\Delta\theta$, where $F$ is the Fisher information matrix and measures how sensitive the policy is along each direction.
We treat $g$ and $F$ as constant within a rollout.
\begin{enumerate}[leftmargin=1.4em]
  \item Step $i$ adds $-\eta(g + \varepsilon_i)$. Summing $k$ steps gives the displacement of \Cref{eq:displacement}.
  \item Substituting it into the quadratic form gives $\tfrac{1}{2} \eta^2 (k g + \textstyle\sum_i \varepsilon_i)^\top
  F (k g + \textstyle\sum_i \varepsilon_i)$.
  \item The signal--signal part is $\tfrac{1}{2} \eta^2 k^2\, g^\top F g = c_{\text{signal}}\, \eta^2 k^2$, so
  $c_{\text{signal}} = \tfrac{1}{2} g^\top F g$ is the squared length of the signal, weighted by sensitivity.
  \item Each cross term contains a single $\varepsilon_i$, whose mean is zero, so it vanishes in expectation.
  \item In the noise--noise part, terms with $i \ne j$ vanish because different mini-batches are independent. Each of
  the $k$ terms with $i = j$ has expectation $\tfrac{1}{2} \operatorname{tr}(F \Sigma)/B$, where $\Sigma$ is the
  gradient covariance of a single response, so a mini-batch of $B$ responses has covariance $\Sigma / B$. Together they
  give $c_{\text{noise}}\, \eta^2 k / B$, with $c_{\text{noise}} = \tfrac{1}{2} \operatorname{tr}(F \Sigma)$.
\end{enumerate}

\section{Why the KL Grows Faster than the Formula}
\label{app:faster}

The formula assumes that the gradient stays the same throughout a rollout. With SC alone at staleness 63 and batch 512
it does not, and the KL added per step keeps speeding up. Most of the speed-up comes from the learning signal pushing
down tokens that are already below the sampler. Three variants of that run, two seeds each, show this. At the end of
the first rollout, SC alone reaches a KL of 0.6--1.1.
\begin{itemize}[leftmargin=1.4em]
  \item Scaling the terms with negative advantage by $\min(1, w)$ brings it to 0.06, about 14$\times$ lower.
  \item Fixing the size of each step brings it to 0.33, about 2.6$\times$ lower.
  \item Flipping the sign of each advantage at random, which removes the learning signal, brings it to 0.004, about
  200$\times$ lower.
\end{itemize}
This is also why a lower learning rate helps more than the formula predicts (\Cref{tab:kl_ratio}).

\section{How the KL Penalty Limits Distance}
\label{app:spring}

Near the sampler, the gradient of $\beta\, \KL(q \,\|\, p_\theta)$ is about $\beta F \Delta\theta$, and the displacement
follows
\begin{equation}
\Delta\theta_{k+1} \;=\; (I - \eta\beta F)\, \Delta\theta_k \;-\; \eta\, (g + \varepsilon_k).
\label{eq:spring}
\end{equation}
Along a direction of curvature $\lambda$, each step shrinks the existing displacement by a factor $1 - \eta\beta\lambda$.
After about $1/(\eta\beta\lambda)$ steps, neither the signal nor the noise term grows any further, so the penalty limits
how far the trainer can move within a rollout. It also means that after $k$ steps, mini-batch $j$ counts with weight
$(1 - \eta\beta\lambda)^{k-j}$, so the older a mini-batch is, the less it counts. A lower learning rate weights every
mini-batch equally, and for the same learning signal, equal weights leave the least noise.

\section{Why a Lower Learning Rate Matches or Beats a Tuned Penalty}
\label{app:lr_vs_penalty}

Four things favor the learning rate in \Cref{fig:kl_penalty}. First, the penalty forgets. Every step it pulls the
trainer back toward the sampler, which undoes part of what earlier mini-batches taught. By the end of a rollout the
update therefore reflects mostly the last few mini-batches and rests on fewer samples. A lower learning rate shrinks
every step equally and forgets nothing. The KL within a rollout shows this: under the lower learning rate it keeps
growing until the last mini-batch, while under a constant penalty it levels off. Second, the learning rate is easy to
set. The KL scales with $\eta^2$, so the measured KL tells you how far to cut, while the right penalty strength depends
on curvature and rollout length and has to be found by search. Third, the penalty is only as good as its KL estimate.
The one-token estimate, $\log q - \log p$ on the sampled token, adds noise to every step. With it, the decaying schedule
with $\beta_0 = 0.3$ ends at 66.9, and with the exact KL over the top 32 tokens of the sampler the same schedule ends at
68.1, close to the 69.9 of the lower learning rate, on average over seeds. Finally, a strong penalty holds back learning too. At $\beta = 0.3$, the KL
stays several times below that of the lower learning rate, and the run ends 10 points lower.

\section{The Largest KL and Collapse across Seeds}
\label{app:seeds}

Far from the sampler, whether a run collapses depends on the seed. We therefore ran three seeds of every
method there (\Cref{fig:multiseed}, \Cref{tab:seeds4b,tab:seeds63}), and two or three seeds of five KL penalties and of the lower learning
rate in \Cref{fig:kl_penalty}. Across these 77 runs, a large KL usually comes before a collapse. Of the 31 runs whose
largest KL before any collapse exceeds 3.5, 26 collapse, and four of the other five fall below 5\% before they
recover. A large KL is not necessary for a collapse, though. Seven of the 33 collapses come with a largest KL between
0.7 and 3.0, while one stable run of SC + TIS at staleness 63 and batch 64 reaches 2.4. A rising KL therefore signals
risk, but no single threshold separates the runs that collapse from those that do not.

\begin{table}[htbp]
  \centering
  \caption{\textbf{4B at batch 16, by seed,} on DAPO-Math-17k at staleness 15. \xmark{} collapses at the step
  given. \cmark{} trains to the end, with its final and best training reward (\%), and its lowest when it falls below
  10\%. Seed 1 is the run of \Cref{fig:4b}.}
  \label{tab:seeds4b}
  \small
  \setlength{\tabcolsep}{4pt}
  \begin{tabular}{@{}lllll@{}}
    \toprule
    Method & Seed 1 & Seed 2 & Seed 3 & Collapsed \\
    \midrule
    Vanilla IS & \xmark{} step 112 & \xmark{} step 416 & \xmark{} step 416 & 3/3 \\
    SC alone & \xmark{} step 544 & \cmark{} 29 (best 55) & \cmark{} 42 (best 49) & 1/3 \\
    SC + TIS & \xmark{} step 304 & \cmark{} 38 (best 61) & \cmark{} 33 (best 61) & 1/3 \\
    SC + MIS & \xmark{} step 192 & \cmark{} 24 (best 54) & \xmark{} step 592 & 2/3 \\
    SC + KL penalty ($\beta = 0.01$) & \cmark{} 37 (best 60) & \cmark{} 46 (best 57) & \cmark{} 27 (best 62) & 0/3 \\
    TIS alone (no SC) & \cmark{} 34 (best 57) & \cmark{} 6 (best 59, low 1.2) & \xmark{} step 320 & 1/3 \\
    MIS alone (no SC) & \xmark{} step 336 & \xmark{} step 336 & \xmark{} step 192 & 3/3 \\
    \bottomrule
  \end{tabular}
\end{table}

\begin{table}[htbp]
  \centering
  \caption{\textbf{0.8B at staleness 63, by seed,} on GSM8K at batch 32 and 64. \xmark{} collapses at the step
  given. \cmark{} trains to the end, with its final and best training reward (\%), and its lowest when it falls below
  10\%. Figures show seed 1, except SC + MIS at batch 32 in \Cref{fig:lowend_runs}c and \Cref{fig:topp} (seed 2).}
  \label{tab:seeds63}
  \small
  \setlength{\tabcolsep}{3pt}
  \resizebox{\linewidth}{!}{%
  \begin{tabular}{@{}lllll@{}}
    \toprule
    Method & Seed 1 & Seed 2 & Seed 3 & Collapsed \\
    \midrule
    \multicolumn{5}{@{}l}{\emph{Batch 32}} \\
    SC alone & \xmark{} step 448 & \cmark{} 8 (best 60, low 2.3) & \xmark{} step 64 & 2/3 \\
    SC + TIS & \xmark{} step 384 & \xmark{} step 192 & \xmark{} step 128 & 3/3 \\
    SC + MIS & \cmark{} 61 (best 71) & \xmark{} step 384 & \cmark{} 56 (best 56, low 1.4) & 1/3 \\
    SC + $\min(1, w)$ & \cmark{} 5 (best 65, low 4.7) & \xmark{} step 128 & \cmark{} 58 (best 62) & 1/3 \\
    SC + top-p & \xmark{} step 576 & \cmark{} 6 (best 66, low 5.9) & \xmark{} step 384 & 2/3 \\
    SC + TIS + top-p & \cmark{} 62 (best 66) & \cmark{} 55 (best 63) & \cmark{} 67 (best 71) & 0/3 \\
    SC + MIS + top-p & \cmark{} 13 (best 64) & \cmark{} 63 (best 68, low 5.1) & \cmark{} 46 (best 63) & 0/3 \\
    TIS alone (no SC) & \xmark{} step 64 & \xmark{} step 64 & \xmark{} step 128 & 3/3 \\
    MIS alone (no SC) & \xmark{} step 64 & \xmark{} step 64 & \xmark{} step 64 & 3/3 \\
    \midrule
    \multicolumn{5}{@{}l}{\emph{Batch 64}} \\
    SC alone & \cmark{} 65 (best 73) & \xmark{} step 64 & \xmark{} step 64 & 2/3 \\
    SC + TIS & \cmark{} 72 (best 72) & \xmark{} step 256 & \cmark{} 59 (best 69) & 1/3 \\
    SC + MIS & \xmark{} step 384 & \cmark{} 67 (best 73) & \xmark{} step 384 & 2/3 \\
    SC + $\min(1, w)$ & \cmark{} 70 (best 70, low 2.1) & \xmark{} step 192 & \xmark{} step 320 & 2/3 \\
    \bottomrule
  \end{tabular}%
  }
\end{table}

\section{The EMA KL Penalty}
\label{app:ema}

We follow \mbox{\citet{venkatraman2026}} and update a sharded copy of the trainer's weights after each step
($e \leftarrow 0.95 e + 0.05 p$, rounded to bf16). The per-token penalty
$\beta (p/q)(e/p - \log(e/p) - 1)$ has expectation $\beta\,\KL(p\,\|\,e)$ under the sampler $q$.
We neither clip nor detach $p/q$ and use the same normalization as the policy gradient.
The original runs use AdamW and TIS on Qwen3-4B-Instruct. We test 0.8B on GSM8K with SGD, with and
without TIS (\mbox{\Cref{tab:ema,fig:ema}}).

\textbf{How fast does the reference move?} The weight on the pre-rollout EMA falls to $0.95^{16}\approx44\%$
after 16 updates and $0.95^{64}\approx3.8\%$ after 64. The sampler stays fixed throughout each rollout.

With TIS at staleness 15, $\beta=0.003$ delays collapse from step 288 to 512. Only $\beta=0.01$ finishes.
At $\beta=0.03$, the ratio $p/q$ reaches 1,758 before collapse, which may explain why the strongest penalty fails first.

\begingroup
\setlength{\intextsep}{6pt}
\begin{table}[H]
  \centering
  \caption{\textbf{EMA KL on GSM8K.} \mbox{\xmark{}} marks the collapse step. \mbox{\cmark{}} gives final and best training
  reward (\%). A dash marks an untested setting.}
  \label{tab:ema}
  \small
  \renewcommand{\arraystretch}{0.95}

  \begin{tabular}{@{}lll@{}}
    \toprule
    Method & Staleness 15, batch 64 & Staleness 63, batch 32 \\
    \midrule
    No correction & \xmark{} step 16 & -- \\
    TIS alone & \xmark{} step 288 & \xmark{} step 64 \\
    SC + TIS & \cmark{} 76 (best 78) & \xmark{} step 384 \\
    SC + KL toward the sampler ($\beta = 0.075$) & -- & \cmark{} 69 (best 70) \\
    \midrule
    EMA KL alone, $\beta = 0.003$ & \xmark{} step 16 & \xmark{} step 64 \\
    EMA KL alone, $\beta = 0.01$ & \xmark{} step 16 & \xmark{} step 64 \\
    EMA KL alone, $\beta = 0.03$ & \xmark{} step 16 & \xmark{} step 64 \\
    TIS + EMA KL, $\beta = 0.003$ & \xmark{} step 512 & \xmark{} step 64 \\
    TIS + EMA KL, $\beta = 0.01$ & \cmark{} 81 (best 84) & \xmark{} step 128 \\
    TIS + EMA KL, $\beta = 0.03$ & \xmark{} step 64 & \xmark{} step 128 \\
    \bottomrule
  \end{tabular}
\end{table}

\begin{figure}[H]
  \centering
  \includegraphics[width=0.95\linewidth]{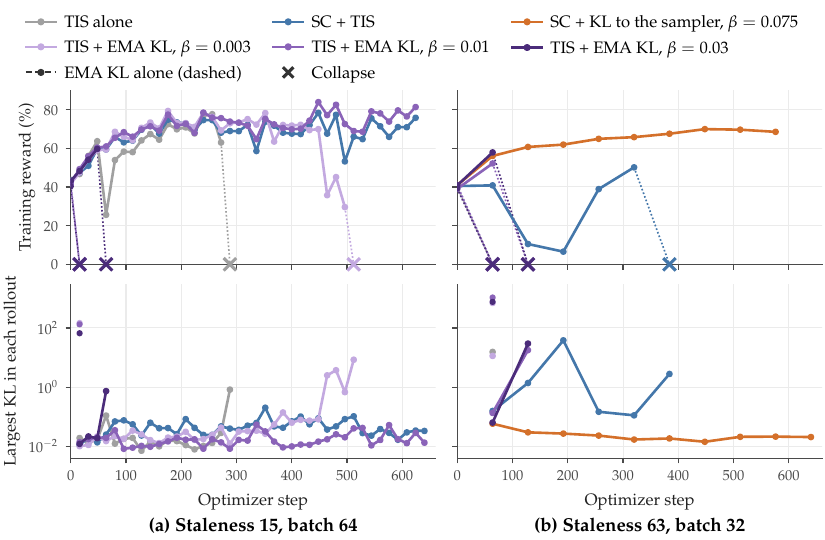}
  \caption{\textbf{EMA KL with and without TIS.} Training reward (top) and maximum KL to the sampler
  per rollout (bottom). Solid purple curves use TIS and dashed curves omit it.}
  \label{fig:ema}
\end{figure}
\endgroup

\end{document}